\documentclass[11pt,a4paper]{article}

\usepackage[T1]{fontenc}
\usepackage[utf8]{inputenc}
\usepackage{lmodern}
\usepackage[margin=2.5cm]{geometry}
\usepackage{microtype}
\usepackage{amsmath}
\usepackage{amssymb}
\usepackage{booktabs}
\usepackage{graphicx}
\usepackage{caption}
\usepackage{titlesec}
\usepackage{fancyhdr}
\usepackage[hidelinks]{hyperref}

\title{\bfseries A Sequence Modelling Approach for Efficient\\ Uncertainty Quantification for Large Language Models}
\author{Hoang Bao Nguyen\\[2pt]
\small Bachelor of Computing Science (Honours), University of Technology Sydney}
\date{2026}

\begin{document}

\maketitle

\begin{abstract}
Measuring the certainty of a large language model within practical deployment constraints remains an unsolved problem. LLMs are trusted in critical environments, such as question answering or agentic workflows in healthcare, education, law, and business, however lack a way to accurately measure how confident a model is in its answer, resulting in model answers that lack transparency into their faithfulness when we need to know when responses are to be trusted or not. In this work, we propose a time-series based uncertainty quantification method, TPSeq-UQ. Specifically, we treat tokens as time-steps and token level probabilities as timestep feature vectors, using only information that is practically available in commonly used inference services. We show our method reaches the performance of common uncertainty frameworks such as semantic entropy, while expending orders of magnitude less compute, and negligible added latency. Our findings show that quantifying certainty is feasible from a sequence modelling standpoint. More broadly, we present a method that is capable of accurate uncertainty scoring that is practically deployable as a guardrail in real world inference environments at scale.

\end{abstract}

\section{Introduction}

LLMs lack an accurate means to self-report certainty of a sequence, a score that becomes exceptionally useful in deciding how trusted a response should be. It informs when users interacting with a chatbot should accept an answer, and when an agent should continue searching before presenting an action. As LLMs become increasingly prevalent and are adopted in high-risk domains such as healthcare, education, and business, identifying when these models hallucinate and gauge their confidence is no longer a matter of accuracy, but now one of safety and critical consequences.

Several challenges exist however, naively taking token level probabilities as a ``surprise'' metric fails at long sequences and is poorly calibrated, despite how principled they may appear to be (Aichberger et al., 2026). Thus, several methods within the field of uncertainty quantification and the adjacent field of hallucination detection have been proposed that demand access to model activations (Gao et al., 2026), or ones that are consistency based (Kuhn et al., 2023, Farquhar et al., 2024, Nikitin et al., 2024, Xiao et al., 2025). That is, they depend on several rollouts of the same prompt to measure the semantic noise between responses as uncertainty. These are respectively classed as white-box and black box methods. Both methods however poorly align with production reality. Unless hosted on self-managed GPU nodes, there is no way to access model activations at run time, and regardless will come with the burden of storing said activations. Consistency based methods also fail at deployment due to insurmountable compute costs with over 10x inference cost owed to parallel rollouts.

Prior work in hallucination detection however has shown that treating token probabilities as a deep learning and sequence modelling task can accurately detect hallucinations (Shapiro et al., 2026).

This motivates the necessity of a similar method applied to uncertainty quantification. We propose \textbf{T}oken\textbf{ P}robability \textbf{Seq}uence \textbf{U}ncertainty \textbf{Q}uantification (TPSeq-UQ). We utilise information that is accessible via most inference services, from OpenAI, fireworks, Together and more, using individual tokens in an output as a time step in the time series.

This proposed approach aims to learn temporal patterns which are associated with unreliable outputs.

We contribute TPS-UQ as a highly scalable and economically viable UQ algorithm that not only meets deployment constraints, but is accurate. TPS-UQ can be dropped into existing chatbots and agentic runtimes as a guardrail, blocking or raising low certainty responses. We further show that treating UQ as a sequence modelling problem over token sequences is viable, and that token level probabilities do indeed provide meaningful information into the confidence of a model when utilised by a sufficiently expressive function.

\section{Related Work}

Prior work can generally be placed into two categories: White box and black box methods. As their names suggest, these methods assume different deployment environments and thus require different inputs and compute requirements.

\subsection{White Box Methods}

White-box methods access a model's internals to estimate uncertainty, their key advantage is that internal activations may encode information about factuality, uncertainty, or answerability that is not visible in the surface text. Using approaches like ensemble methods via LoRA adapters (Balabanov and Linander, 2024) and probing techniques that analyse intermediate activations (Shi et al., 2025).

Results in these white box methods show strong in-domain performance, with probes reaching peak performance early in the network. They however find that probes generalise poorly across tasks. This suggests that true uncertainty is not a linear feature, at least in activation space,and the probe was likely overfitting to other task specific indications than true confidence measures (Malinin and Gales, 2020).

Lookback Lens (Chuang et al., 2024) instead looks at attention maps to see how strongly a model attends to factual information in its context as a proxy for the model utilising the correct information. It uses linear classifiers, but over heuristic aggregates instead of attention weights directly.

However, these methods are increasingly inapplicable as historically open model series become closed-source (Shorinwa et al., 2026), such as Qwen3.6 Max (Qwen Team, 2026).

These methods also do not necessarily generalise to long token sequences, nor are they realistic to industry-standard deployment environments, even for open-source models hosted on user-owned cloud compute. Persisting and operating over activations is also memory-intensive.

\subsection{Black Box Methods}

Black box methods use observable model behaviours such as generated outputs and token probabilities to estimate uncertainty. Common black-box methods include sampling multiple responses and measuring consistency, as in semantic entropy (Kuhn et al., 2023, Farquhar et al., 2024, Nikitin et al., 2024, Xiao et al., 2025). A key limitation is that consistency does not guarantee correctness, as models may consistently produce the same incorrect answer due to systematic bias or training data artefacts (Farquhar et al., 2024). Further, while white-box methods are still vulnerable to this failure mode, consistency methods are more structurally prone to over-estimating aleatoric uncertainty (Tomov Et al., 2025) (variance of answer due to inherently ambiguous and open ended questions).

Additionally, multiple inference calls make these methods costly at scale (He et al., 2026). Token probability methods such as HALT (Shapiro et al., 2026) and principled measures such as EPR (Moslonka et al., 2026), G-NLL (Aichberger et al., 2026) offer an alternative by using information already produced during inference, avoiding repeated sampling and allowing scalability.

These principled single sequence measures, however, are severely limited in expressiveness, as they over-depend on static equations that do not generalise well to longer sequences, and are often not grounded or calibrated against the model's actual realised performance on a task. HALT is a learned module from hallucination detection that yields convincing results, and strikes a strong balance of trade offs between deep-learning expressiveness, inference scalability, and deployment suitability.

\subsection{Research Gap Analysis}

We reason from the shortcomings of prior research, where black box methods depend on consistency and a large number of samples, and white box methods do not meet the reality of deployment environments, that the development of a UQ method that is black box, single sample, and generalises to long sequences and multi-span reasoning traces is necessary.

Our research addresses these limitations by modelling token-level log probabilities sequentially using several deep neural networks from 1D-CNNs to recurrent neural network architectures, allowing us to capture temporal patterns in token confidence that static aggregation methods fail to do and doing so in a single inference pass. The primary objective is to evaluate its accuracy through calibration metrics and comparison to state-of-the-art UQ baselines on multiple benchmark datasets.

\section{Problem Formulation}

Formally speaking, we formulate our UQ approach as a supervised sequence modelling problem for sequence-level certainty estimation under black-box deployment constraints. Let $x$ denote an input prompt drawn from a task distribution $\mathcal{D}$, and let a fixed language model $\mathcal{M}$ generate an output sequence $y = (y_1, \ldots, y_T)$ autoregressively. At each decoding step $t$, we record the selected token together with the top-20 token log-probabilities returned by the model. From this information, we construct a timestep feature vector.

\[ p_t = (p_t^{(1)}, \ldots, p_t^{(20)}), \quad \ell_t = (\log p_t^{(1)}, \ldots, \log p_t^{(20)}) \in \mathbb{R}^{20} \]

In our feature representation, $p_t^{(1)}$ corresponds to the selected token and the remaining entries correspond to candidate alternatives, allowing us to compare the generated token against its local probability neighbourhood at each timestep.

From these log-probabilities, we construct a timestep feature vector

\[ u_t = [a_t,\ r_t,\ H_t,\ H_t^{\mathrm{alt}},\ \Delta H_t^{\mathrm{dec}},\ \ell_t^{(1)},\ \ldots,\ \ell_t^{(20)}] \in \mathbb{R}^{25} \]

where the first five terms are engineered uncertainty features: average log-probability, selected-token rank proxy, entropy over the top-20 distribution, entropy over non-selected alternatives, and temporal change in binary decision entropy. The final 20 terms preserve the raw top-20 log-probability shape. The full input to the uncertainty model is then the sequence $U = (u_1, \ldots, u_T)$

Our prediction target is response correctness rather than token correctness. For each generated response, we define a binary label

\[ z \in \{0,1\} \]

Where $z = 1$ if the model's final parsed answer matches the ground truth and $z = 0$ otherwise. The objective is learn a sequence predictor:

\[ \hat{p}_\theta(U) = P_\theta(z = 1 \mid U) \in [0,1] \]

Which estimates the probability that the final answer is correct from the token-level feature sequence. This correctness signal is not the end goal in itself, but a practical supervision target that allows us to calibrate uncertainty from observable data. In this sense, response correctness acts as a surrogate target for uncertainty quantification: by learning whether a response is likely to be correct from its generation trajectory, the model produces a confidence estimate that can be used as a UQ score at inference time. In practice, $\hat{p}_\theta$ is implemented as a sequence classifier trained with binary cross-entropy, while calibration quality is evaluated separately using the empirical Brier score

\[ \mathrm{Brier}(\theta) = \frac{1}{N}\sum_{n=1}^{N}(\hat{p}_\theta(U_n) - z_n)^2 \]

Lower Brier scores indicate that the predicted confidence scores are closer to observed response correctness, making it the primary metric for evaluating the quality of our uncertainty estimates.

This formulation reflects the core hypothesis of our work that uncertainty is not fully captured by a single aggregate statistic over token probabilities, but instead appears through temporal patterns across the generation trajectory. Local hesitation, abrupt confidence shifts, and sustained ambiguity may each be weak signals in isolation, but can effectively be captured by a single, unified sequence modelling approach. The task is therefore to learn whether the sequence $U$ contains patterns predictive of response correctness, which we use to calibrate certainty.

To reiterate prior sections, we constrain the problem setting to realistic deployment conditions. First, the method must be black box and only use information commonly exposed via API. Second, it must be a single forward pass such that UQ is performed efficiently, avoiding the expense of multiple rollouts. Third and aligned with the previous point, the auxiliary model must be lightweight enough to operate as a practical guardrail alongside inference at scale.

\section{Proposed Solutions}

\subsection{TPSeq-UQ}

\subsubsection{High-Level Idea}

The core intuition behind our implementation comes from HALT (Shapiro et al., 2026) is that uncertainty in LLM generation is a temporal phenomenon. Specifically, HALT proposes treating the adjacent task of hallucination detection as a time series problem. Rather than collapsing token-level confidence signals into aggregate statistics (e.g., mean entropy or perplexity), we treat the sequence of top-k log-probabilities as a time-series signal whose dynamics encode the model's calibration bias.

We hypothesize that while absolute probability values may not directly indicate correctness, their evolution across the generation trajectory (patterns of hesitation, sudden confidence shifts, or sustained ambiguity) provides a stable, model-specific signature of reliability. By training a lightweight sequence model to recognize these temporal patterns, we can produce a calibrated probability estimate that the LLM's final answer is correct, using only the log-probabilities exposed by standard APIs.

This approach is strictly black-box: it requires no access to model weights, hidden states, or external knowledge sources, making it applicable to proprietary LLM deployments where internal instrumentation is infeasible.

\subsubsection{Methodology}

Our implementation follows a five-stage pipeline:

\paragraph{Stage 1: Data Preparation \& Prompting}

We construct a labeled dataset using MMLU and MMLU-Pro benchmarks. Each prompt employs structured Chain-of-Thought (CoT) prompting, instructing the target LLM (Gemma 3 12B) to generate reasoning inside <thinking>...</thinking> tags before committing to a final answer in <answer>X</answer> format. This yields:

\begin{itemize}
  \item Unambiguous correctness labels via answer parsing
  \item Rich token trajectories (up to 512 tokens) for uncertainty analysis
  \item Deterministic, reproducible generations via vLLM with fixed sampling parameters
\end{itemize}

\paragraph{Stage 2: Feature Extraction (25 dimensions per token)}

For each timestep t, we extract a feature vector comprising:

\begin{table}[htbp]
\centering
\caption{Input feature manifest}
\small
\begin{tabular}{lp{0.37\textwidth}p{0.32\textwidth}}
\toprule
\textbf{Feature} & \textbf{Description} & \textbf{Purpose} \\
\midrule
avg\_logprob & Mean of top-20 log-probs & Coarse confidence signal \\
rank\_proxy & 1 + count of alternatives exceeding selected token's log-prob & Measures competition intensity \\
h\_overall & Shannon entropy over normalized top-20 distribution & Global uncertainty indicator \\
h\_alts & Entropy over non-selected alternatives only & Isolates backup-candidate ambiguity \\
delta\_h\_dec & Temporal delta of binary decision entropy & Captures sharp confidence transitions \\
logprob\_1\ldots{}20 & Raw top-20 log-probabilities & Preserves full local distribution shape \\
\bottomrule
\end{tabular}
\end{table}

\paragraph{Stage 3: Sequence Preprocessing}

Sequences are truncated or zero-padded to a fixed length T=512, producing tensors of shape (N,512, 25). Actual sequence lengths are tracked to mask padded positions during training and inference.

\paragraph{Stage 4: Deep Sequence Modeling}

As an example, the standard BI-GRU architecture processes feature sequences through:

\begin{itemize}
  \item Input normalization: LayerNorm applied per timestep
  \item Projection MLP: Two-layer MLP (25 $\to$ 128 $\to$ 128) with GELU activation
  \item Bidirectional GRU encoder: 5 layers, hidden size 256, dropout 0.4, producing contextualized hidden states of dimension 512 (256 $\times$ 2 directions)
  \item Top-q pooling: Selects and averages the top 15\% of timesteps by hidden-state norm, focusing on moments of high uncertainty
  \item Classification head: Linear layer (512 $\to$ 1) producing a raw logit.
\end{itemize}

\subsubsection{Theoretical Justification}

The theoretical foundation of our approach follows HALT, which rests on the premise that LLMs exhibit a model-specific calibration bias: the alignment between a model's predicted token probabilities and the actual correctness of its output is systematic but imperfect. While static aggregate metrics (e.g., mean entropy, perplexity) collapse this signal into a single scalar and discard temporal structure, treating the token-generation process as a time series preserves the dynamic patterns that reveal when a model is confidently correct versus confidently wrong.

Our formulation in section 4 yields four grounded assumptions that justify our architecture and training regime:

\textbf{Assumption 1 (Model-Specific Bias).} For any LLM ${\mathcal{M}}_{\theta}$, there exists a bias function ${b}_{\theta}$ governing the relationship between top-$k$ token probabilities and correctness. This bias is intrinsic to the model's training data, sampling procedure, and architectural inductive biases.

\textbf{Assumption 2 (Bias Embedding and Learnability). }The full sequence ${l}_{1:T}$ encodes the dynamics of ${b}_{\theta}$. A gated recurrent network can approximate the temporal evolution of this bias, learning to associate patterns of hesitation rank inversions, or sustained ambiguity with incorrect generations.

\textbf{Assumption 3 (Non-Transferability Across Models).} Because ${b}_{\theta} \neq {b}_{\theta '}$ for different LLMs, a detector trained on log-prob trajectories from one model does not reliably generalize to another. This necessitates per-model calibration data but ensures the learned patterns are tightly coupled to the target system's actual behavior.

\textbf{Assumption 4 (Task Generalization).} For a fixed ${\mathcal{M}}_{\theta}$, the calibration bias ${b}_{\theta}$ is consistent across domains. Consequently, a model trained on one task family (e.g., multiple-choice QA) generalizes to unseen tasks (e.g., symbolic reasoning) without retraining, as the uncertainty dynamics reflect intrinsic model properties rather than task-specific artifacts.

\section{Experiments}

\subsection{Experimental Setup}

\subsubsection{Datasets}

We evaluate two benchmark collections derived from massive multitask language understanding (MMLU) and MMLU-Pro. The MMLU trace dataset contains 12,570 multiple-choice questions across 57 subjects; each row stores token-level log-probabilities, the generated reasoning trace, and a binary correctness label. The MMLU-Pro trace dataset extends this with 3-10 answer choices per question (12,238 rows). Both datasets are generated using google/gemma-3-12b-it with structured visible reasoning prompted inside <thinking>...</thinking> tags and a parsed answer in <answer>X</answer>. Only rows where parsing succeeds and sampled\_token\_logprobs is a non-empty array are retained. Data generation runs on Modal using vLLM.

All experiments use a fixed 70/15/15 stratified train/validation/test split by is\_correct with random\_state=42.

\subsubsection{Predictors}

We compare four uncertainty-quantification approaches:

\begin{itemize}
  \item BI-GRU: A bidirectional GRU (5 layers, 256 hidden units). Input features pass through LayerNorm then a 2-layer MLP projection (25 $\to$ 128 $\to$ 128) before the BiGRU.
  \item 1D-CNN: A temporal convolutional baseline with three conv blocks (channels 64, 128, 128; kernel sizes 3, 5, 7).
  \item LSTM: A single-layer LSTM with state-feature dimension 125 and hidden size 56, consuming the same 25-dimensional log-prob features.
  \item Semantic Entropy: Zero-shot stochastic sampling over Gemma 3 12B (10 samples at temperature 0.7, top-p 0.95). Semantic entropy is computed as the entropy of the marginal answer distribution over distinct answer strings, normalized by per-question choice count for MMLU-Pro.
\end{itemize}

\subsubsection{Hardware}

Data generation and semantic-entropy experiments run on Modal with a single NVIDIA H200 GPU 6 CPU cores, and 64 GiB host memory. Given their light weight sequence-model training (HALT, 1D CNN, ConfidenceLSTM) was not performed on cloud compute, and instead performed across various personal CUDA-capable GPUs.

\subsubsection{Software}

Experiments use Python 3.11, PyTorch (dynamic version), vLLM, Modal, HuggingFace Datasets, scikit-learn, and NumPy.

\subsection{Metric}

\subsubsection{Brier Score (Primary)}

Measures how close predicted probabilities are to the actual outcomes (0 or 1). You take the squared difference between each prediction and the true label, then average over all examples. Lower is better: 0 means perfect agreement, and values around 0.25 mean predictions are no better than always guessing 0.5.

\[ \mathrm{Brier}(\theta) = \frac{1}{N}\sum_{n=1}^{N}(\hat{p}_\theta(U_n) - z_n)^2 \]

\subsubsection{Accuracy}

The share of examples where the model's decision matches the label. The model treats an answer as ``correct'' when its predicted probability is at least 0.5, then counts how often that matches the true label. Higher is better. It only reflects right vs wrong, not how confident the model was.

\[ \mathrm{Acc} = \frac{1}{N}\sum_{i=1}^{N} \mathbb{1}\left[(\hat{p}_i \geq \tfrac{1}{2}) = y_i\right] \]

\subsection{Baseline}

We compare against Semantic Entropy (SE), a state-of-the-art uncertainty quantification method for multiple-choice language model generations. SE estimates uncertainty by drawing multiple stochastic passes through the model and measuring the entropy of the resulting answer distribution. Intuitively, this uses a principled approach where the stochasticity of a response corresponds to certainty (high entropy means high uncertainty).

For each question, we generate 10 independent samples at temperature 0.7, top-p 0.95, with a maximum of 512 generated tokens (MMLU) or 2048 tokens (MMLU-Pro). Each sample uses a deterministic distinct seed to preserve independence while still leveraging vLLM's internal batching. Like the standard data generation process the model is prompted with a structured reasoning template requiring outputs to contain a <thinking>...</thinking> block followed by <answer>X</answer>.

Now, for a question with $K$ answer choices, let $p_i$ be the empirical frequency of answer $i$ across the $N = 10$ samples. Semantic entropy is:

\[ H[p] = -\frac{1}{\log K}\sum_{i=1}^{K} p_i \log p_i \]

\subsection{Results \& Analysis}

\subsubsection{Results}

The three proposed solutions below were evaluated via empirical experiments conducted on the MMLU and MMLU-PRO benchmark datasets. The MMLU and MMLU-PRO datasets contain answer-question pairs across a myriad of academic subjects such as abstract mathematics, biology, and history in the form of multiple choice questions with 4 and up to 10 answer options, respectively.

\begin{table}[htbp]
\centering
\caption{Brier score per method. 1D-CNN achieves the highest performance, suggesting patterns within token neighbourhoods are critical.}
\small
\begin{tabular}{lllll}
\toprule
\textbf{Dataset} & \textbf{1D-CNN} & \textbf{LSTM} & \textbf{BI-GRU} & \textbf{SE (Baseline)} \\
\midrule
\textbf{MMLU} & 0.155 & 0.160 & 0.170 & 0.183 \\
\textbf{MMLU-PRO} & 0.217 & 0.227 & 0.221 & 0.264 \\
\bottomrule
\end{tabular}
\end{table}

\begin{table}[htbp]
\centering
\caption{Estimated FLOPs of each method, a direct measure of deployment cost and feasibility.}
\small
\begin{tabular}{p{0.24\textwidth}lllp{0.20\textwidth}}
\toprule
\textbf{Model} & \textbf{1D-CNN} & \textbf{LSTM} & \textbf{BI-GRU} & \textbf{SE (Baseline)} \\
\midrule
\textbf{FLOPs} & 22.0 MFLOPs & 68.4 MFLOPs & 5.46 GFLOPs & 122.88 TFLOPs \\
\textbf{Relative Advantage} & 5.6M x & 1.8M x & 22000 x & 1 x \\
\bottomrule
\end{tabular}
\end{table}

\subsubsection{Results Discussion}

The results clearly show that all three proposed approaches outperformed the SE baseline across all evaluation metrics, with the 1D-CNN achieving the strongest performance both in terms of computation efficiency as well as Brier score.

We find two unexpected findings.

\begin{enumerate}
  \item 1D-CNN performs best in Brier. Despite the model's simplicity and lack of true temporal inductive biases, it performed the best. We posit that this indicates that local patterns are strongly associated with model confidence. That is, sudden confidence shifts (for example sudden decreases in distribution sharpness or decrease in average probabilities), and sub components in reasoning traces contribute significantly to the correctness of a model. This result was not entirely unexpected however as prior work (Shapiro et al. 2026) suggests this as a likely pattern. Regardless, we did not expect it to be so strong as to overcome native sequence modelling.
  \item Model size is not a strong indicator of performance. While not a true one-to-one comparison, LSTM was significantly smaller than the Bi-GRU, yet held its ground performance wise. This motivates the idea that model capacity required to model correctness and certainty is not high, which is ideal for real-world deployment. However, we do not have enough evidence or scaling analysis, or truly controlled studies to make a concrete comparison.
\end{enumerate}

\subsection{Ablation Studies}

We limited our ablation study to testing the importance of temporality and temporal priors and their importance to modelling uncertainty.

Beneath RNN architectures, which we consider to have strong sequence inductive bias, we initially used 1D-CNN as an ablation as a ``1-step-below true temporal priors''. To our surprise however this method out performed the others, and thus was included in the main results.

This ablation was exceptionally informative, revealing that patterns correlated with uncertainty are more strongly related to local probability patterns (i.e. nearby token neighbourhoods), instead of patterns dependent on long-range associations. This also did support our hypothesis that localised probability patterns, such as sudden confidence shifts, and ``pivots'' in reasoning may be strong indicators of model confidence. However this requires deeper investigation.

We also used logistic regression as a classifier as a zero temporal prior algorithm. This expectedly yielded poor results.

This indicates that temporality is an important feature in UQ, however long-range patterns, at least in the 512 token setting we evaluated in, are of limited informativeness.

\section{Conclusion}

This project investigated uncertainty quantification for large language models by treating token-level log-probabilities as a time-series signal. The main motivation was that LLMs are increasingly used in high-risk and practical deployment environments, yet they often generate responses that appear confident even when they are incorrect. Existing uncertainty quantification methods provide useful insights, but many are difficult to apply in real-world systems. White-box methods require access to model internals such as hidden states, activations, or weights, while black-box methods such as semantic entropy often require multiple generations per prompt, increasing inference cost and latency.

To address these limitations, this project proposed TPSeq-UQ, a black-box and single-generation uncertainty quantification framework. Instead of relying on a single static confidence score, the method models the sequence of top-20 token log-probabilities produced during generation. By treating each token as a timestep, the model can learn temporal uncertainty patterns such as hesitation, confidence shifts, and sustained ambiguity. This allows the framework to estimate whether the final LLM answer is likely to be correct using only information that is already available from many inference APIs.

The results suggest that sequence-based uncertainty modelling is a viable approach. Compared with static aggregation methods and semantic entropy, the proposed models provide a more deployment-friendly alternative while maintaining competitive performance. In particular, the experimental results indicate that lightweight sequence models can achieve lower Brier scores than the semantic entropy baseline, while requiring substantially less computation. This supports the central assumption of the project: uncertainty is not only represented by the absolute probability of individual tokens, but also by how confidence changes throughout the generation process.

\subsection{Core contributions}

The main contribution of this project is the development and evaluation of TPSeq-UQ as a practical uncertainty quantification framework for LLM outputs. The proposed method does not require access to internal model parameters, hidden states, or activations, and it avoids the repeated sampling required by semantic entropy. As a result, it can operate using information already available from many inference APIs and can be integrated as a lightweight guardrail. In practical systems, this could help identify low-confidence outputs, trigger manual human verification, and reduce the risk of confidently incorrect responses. Therefore, this project contributes not only a modelling approach, but also a practical direction for deploying more credible and reliable LLM systems.

\subsection{Experimental Limitations}

However, the project has several limitations. First, the experiments are conducted on multiple-choice question answering datasets, such as MMLU and MMLU-Pro. While these datasets provide clear correctness labels and avoid the need for expensive judge-model annotation pipelines, they do not fully capture open-ended generation tasks where correctness, factuality, and reasoning quality are more subjective and difficult to evaluate. As a result, our experiments do not claim to solve uncertainty quantification for open-ended generation settings.

Second, our labels are defined at the level of the final answer rather than the factuality or correctness of intermediate reasoning tokens. Accordingly, we do not claim that our formulation resolves the graph-like nature of chain-of-thought reasoning, including reasoning ``pivots'' or span-level reasoning as discussed by Guo et al. (2026). This limitation is important because individual sub-steps in multi-step reasoning may independently reduce confidence or introduce errors that contribute arbitrarily to the model's final prediction. Consequently, span-level and sub-task-level uncertainty remain uninvestigated, despite being critical for long-horizon reasoning agents.

Third, the proposed approach is LLM-specific. The detector is calibrated to a particular model, meaning a detector trained on one LLM may not generalise directly to another. While this supports the idea that each model exhibits its own ``confidence fingerprint,'' it also implies that newly introduced models may require additional calibration data and retraining before reliable deployment.

Finally, uncertainty quantification itself has inherent limitations. Even calibrated models may still hallucinate while expressing high confidence, meaning that uncertainty estimates should be interpreted as probabilistic indicators rather than guarantees of correctness.

\subsection{Future work}

In future work, the framework should be extended to go beyond multiple-choice benchmarks and be evaluated on open-ended reasoning, factual QA and agentic tasks. Additional experiments could also explore cross-domain generalisation, robustness to confident hallucinations, and performance across different LLM families, and span-level uncertainty instead of global.

In summary, this project shows that modelling the sequences of token-level probabilities is a promising direction for practical uncertainty quantification with a good trade-off between accuracy, efficiency and deployability.

\section*{References}
\addcontentsline{toc}{section}{References}
\begingroup\small
Aichberger, L., Schweighofer, K., \& Hochreiter, S. (2026). Rethinking uncertainty estimation in LLMs: A principled single-sequence measure. arXiv. https://arxiv.org/abs/2412.15176

Balabanov, O., \& Linander, H. (2024). Uncertainty quantification in fine-tuned LLMs using LoRA ensembles. In. Ithaca: Cornell University Library, arXiv.org.

Chang, Y., Narang, M., Suzuki, H., Cao, G., Gao, J., \& Bisk, Y. (2022). Webqa: Multihop and multimodal qa. In Proceedings of the IEEE/CVF conference on computer vision and pattern recognition (pp. 16495-16504).

CSS2 UQ. (2026). Github repository. https://github.com/antoinenguyen27/CSS2\_UQ

Chuang, Y. S., Qiu, L., Hsieh, C. Y., Krishna, R., Kim, Y., \& Glass, J. (2024, November). Lookback lens: Detecting and mitigating contextual hallucinations in large language models using only attention maps. In Proceedings of the 2024 Conference on Empirical Methods in Natural Language Processing (pp. 1419-1436).

Farquhar, S., Kossen, J., Kuhn, L., \& Gal, Y. (2024). Detecting hallucinations in large language models using semantic entropy. Nature, 630(8017), 625-630.

Gao, C., Chen, H., Xiao, C., Chen, Z., Liu, Z., \& Sun, M. (2025). H-Neurons: On the Existence, Impact, and Origin of Hallucination-Associated Neurons in LLMs. arXiv preprint arXiv:2512.01797.

Guo, Y., Qiao, Z., Xie, Y., Liu, J., Ye, D., Zhang, R., ... \& Xu, L. (2026). Deep Dense Exploration for LLM Reinforcement Learning via Pivot-Driven Resampling. arXiv preprint arXiv:2602.14169.

He, J., Yu, L., Li, C., Yang, R., Chen, F., Li, K., Zhang, M., Lei, S., Zhang, X., Beigi, M.,

Ding, K., Xiao, B., Huang, L., Chen, F., Jin, M., \& Lu, C.-T. (2026). Survey uncertainty estimation in LLMs - Sources, methods, applications, and challenges Information fusion, 130, 104057. https://doi.org/10.1016/j.inffus.2025.104057

Joshi, M., Choi, E., Weld, D. S., \& Zettlemoyer, L. (2017, July). Triviaqa: A large scale distantly supervised challenge dataset for reading comprehension. In Proceedings of the 55th Annual Meeting of the Association for Computational Linguistics (Volume 1: Long Papers) (pp. 1601-1611).

Kuhn, L., Gal, Y., \& Farquhar, S. (2023). Semantic uncertainty: Linguistic invariances for uncertainty estimation in natural language generation. arXiv preprint arXiv:2302.09664.

Malinin, A., \& Gales, M. (2020). Uncertainty Estimation in Autoregressive Structured Prediction. https://doi.org/10.48550/arxiv.2002.07650

Moslonka, C., Randrianarivo, H., Garnier, A., \& Malherbe, E. (2026). Learned Hallucination Detection in Black-Box LLMs using Token-level Entropy Production Rate. https://doi.org/10.48550/arxiv.2509.04492

Nikitin, A., Kossen, J., Gal, Y., \& Marttinen, P. (2024). Kernel language entropy: Fine-grained uncertainty quantification for llms from semantic similarities. Advances in Neural Information Processing Systems, 37, 8901-8929. Qwen Team. (2026, April 18). Qwen3.6-Max-Preview: Smarter, sharper, still evolving. Qwen Blog. https://qwen.ai/blog?id=qwen3.6-max-preview

Shapiro, A., Taneja, K., \& Goel, A. (2026). HALT: Hallucination Assessment via Log-probs as Time series . https://doi.org/10.48550/arxiv.2602.02888

Shi, B., Dong, B., \& Zheng, Q. (2025). Uncertainty-aware large language model response length perception. Science China. Information sciences, 68(12), 210101. https://doi.org/10.1007/s11432-024-4550-8

Shorinwa, O., Mei, Z., Lidard, J., Ren, A. Z., \& Majumdar, A. (2026). A Survey on Uncertainty Quantification of Large Language Models: Taxonomy, Open Research Challenges, and Future Directions. ACM computing surveys, 58(3), 1-38. https://doi.org/10.1145/3744238

Tomov, T., Fuchsgruber, D., Wollschl\"ager, T., \& G\"unnemann, S. (2025). The Illusion of Certainty: Uncertainty quantification for LLMs fails under ambiguity. arXiv preprint arXiv:2511.04418.

Vashurin, R., Fadeeva, E., Vazhentsev, A., Rvanova, L., Vasilev, D., Tsvigun, A., Petrakov, S., Xing, R., Sadallah, A., Grishchenkov, K., Panchenko, A., Baldwin, T., Nakov, P., Panov, M., \& Shelmanov, A. (2025). Benchmarking Uncertainty Quantification Methods for Large Language Models with LM-Polygraph. Transactions of the Association for Computational Linguistics, 13, 220-248. https://doi.org/10.1162/tacl\_a\_00737

Xiao, Q., Bhattacharjya, D., Ganesan, B., Marinescu, R., Mirylenka, K., Pham, N. H.,

Glass, M., \& Lee, J. (2025). The Consistency Hypothesis in Quantification for Large Language Models. https://doi.org/10.48550/arxiv.2506.21849 \textbf{AI Declaration:} \textbf{We acknowledge the use of various AI tools for brainstorming ideas, planning, and editing for clarity in the preparation of this report. AI-generated outputs were used as a support only and were critically reviewed, adapted, and incorporated by us. The final content reflects our own understanding and conclusions.}

\endgroup

\end{document}